\documentclass[11pt]{article}

\usepackage[preprint]{acl}
\usepackage{times}
\usepackage{latexsym}
\usepackage[T1]{fontenc}
\usepackage[utf8]{inputenc}
\usepackage{microtype}
\usepackage{inconsolata}
\usepackage{amsmath}
\usepackage{amssymb}
\usepackage{amsthm}
\usepackage{booktabs}
\usepackage{graphicx}
\usepackage{xcolor}
\usepackage{enumitem}
\usepackage{xspace}
\usepackage{tikz}
\usetikzlibrary{arrows.meta,calc,positioning}
\usepackage{algorithm}
\usepackage{algpseudocode}

\newtheorem{theorem}{Theorem}
\newtheorem{proposition}{Proposition}
\newtheorem{assumption}{Assumption}
\newcommand{\method}{\textup{\textsc{Sieve}}\xspace}
\newcommand{\bad}{\mathsf{Bad}}
\newcommand{\ab}{\bar\alpha}
\newcommand{\bb}{\bar\beta}

\title{How Much Should a Verifier Read at Once? Reliability-Aware Interval Search for Errors in Long Reasoning Traces}

\author{
Yuhang Chen$^{1}$,
Zhaoyu Lin$^{2}$,
Mingrui Cao$^{2}$,
Xinyue Tang$^{1}$,
Haotian Guo$^{1}$\\
$^{1}$College of Computer Science \& Technology, Zhejiang University of Technology\\
$^{2}$School of Computer Science, University of Nottingham Ningbo China
}

\begin{document}
\maketitle

\begin{abstract}
Asking a verifier whether a block of reasoning steps contains an error, and
splitting only those that do, finds a long trace's few faulty steps with fewer
checks than step-by-step verification.  Such search usually halves
blocks and trusts every verdict equally, yet a language-model verifier misses
more errors in longer blocks, and its repeated verdicts on one prompt are
correlated.  We present \method, which calibrates miss and false-alarm rates by
block length and prompt view, decides each block with at most one vote per view,
and plans splits with a dynamic program that can skip queries and infer a
sibling's verdict.  We prove that the test controls both error types when views
are independent and rates lie below their bounds, and that the plan is optimal
among binary plans.  With a Qwen2.5-14B verifier on four tasks, the miss
rate rises from 7.4\% on one step to 55.7\% on 32 or more, so \method seldom
reads over 31 steps at once.  It recovers the exact faulty steps of 92.0\% of
traces, against 89.6\% for halving, with 47\% fewer step-reads.  Views of one model
remain correlated: audits err on 8.7\% of traces against a nominal 5\%, half
the error of repeated prompting.
\end{abstract}

\section{Introduction}
\label{sec:intro}

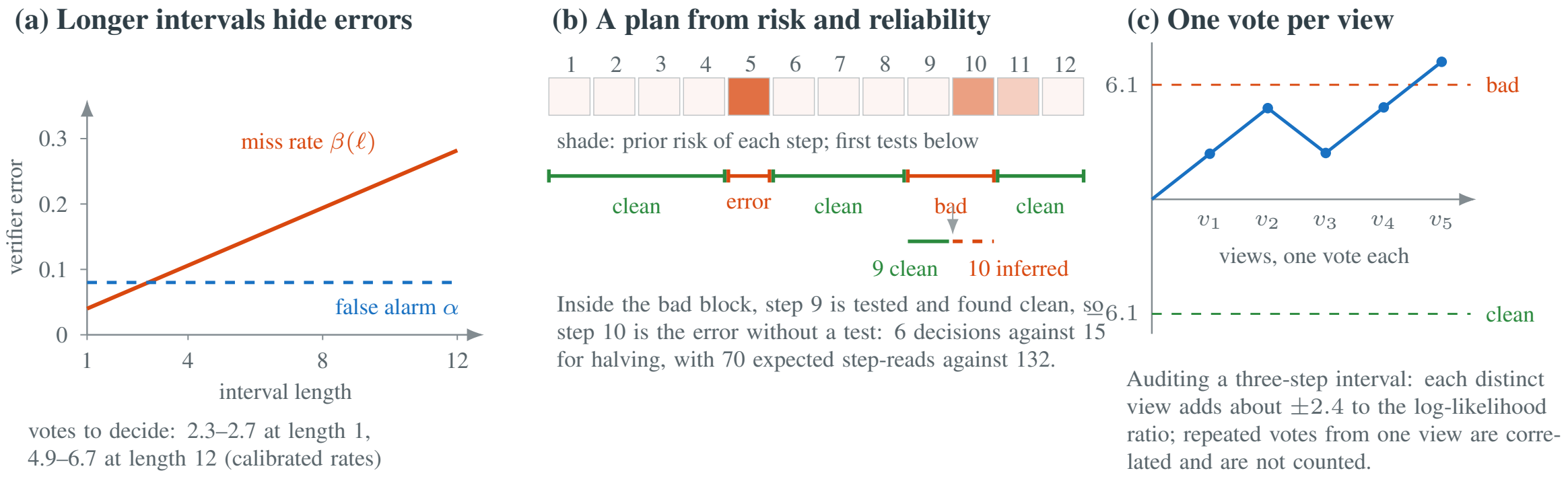
\begin{figure*}[t]
\centering
\resizebox{\textwidth}{!}{
\definecolor{vInk}{HTML}{2F3E46}
\definecolor{vErr}{HTML}{D9480F}
\definecolor{vPlan}{HTML}{1971C2}
\definecolor{vOk}{HTML}{2B8A3E}
\def\fsm{\fontsize{7}{8.4}\selectfont}
\begin{tikzpicture}[
  >=Latex,
  head/.style={anchor=west, text=vInk, font=\small\bfseries},
  note/.style={text=vInk!80, font=\fsm, align=left, anchor=north west},
  tick/.style={font=\fsm, text=vInk!80},
]
\node[head] at (-0.55,3.35) {(a) Longer intervals hide errors};
\begin{scope}[x=0.36cm, y=7cm]
\draw[->, vInk!60, line width=0.5pt] (1,0) -- (12.8,0);
\draw[->, vInk!60, line width=0.5pt] (1,0) -- (1,0.36);
\foreach \x in {1,4,8,12} {\draw[vInk!60] (\x,0) -- (\x,-0.008); \node[tick, anchor=north] at (\x,-0.008) {\x};}
\foreach \y in {0,0.1,0.2,0.3} {\draw[vInk!60] (1,\y) -- (0.8,\y); \node[tick, anchor=east] at (0.8,\y) {\y};}
\node[tick, anchor=north] at (6.9,-0.055) {interval length};
\node[tick, rotate=90, anchor=south] at (-0.55,0.18) {verifier error};
\draw[vErr, line width=1.2pt] (1,0.04) -- (12,0.282);
\draw[vPlan, line width=1.0pt, dashed] (1,0.08) -- (12,0.08);
\node[note, text=vErr] at (5.2,0.33) {miss rate $\beta(\ell)$};
\node[note, text=vPlan] at (8.0,0.075) {false alarm $\alpha$};
\end{scope}
\node[note, text width=4.3cm] at (-0.4,-0.8)
  {votes to decide: 2.3--2.7 at length 1,\\4.9--6.7 at length 12 (calibrated rates)};

\node[head] at (5.2,3.35) {(b) A plan from risk and reliability};
\def\cw{0.48}
\foreach \t/\p in {1/2,2/2,3/2,4/2,5/30,6/2,7/2,8/2,9/2,10/20,11/10,12/2} {
  \pgfmathsetmacro{\sh}{min(80,\p*2.6)}
  \fill[vErr!\sh] ({5.3+(\t-1)*\cw},2.35) rectangle ({5.3+\t*\cw-0.04},2.75);
  \draw[vInk!30, line width=0.3pt] ({5.3+(\t-1)*\cw},2.35) rectangle ({5.3+\t*\cw-0.04},2.75);
  \node[tick] at ({5.3+(\t-0.5)*\cw},2.9) {\t};
}
\node[note] at (5.25,2.3) {shade: prior risk of each step; first tests below};
\foreach \a/\b/\c/\lab in {1/4/vOk/clean, 5/5/vErr/error, 6/8/vOk/clean, 9/10/vErr/bad, 11/12/vOk/clean} {
  \draw[\c, line width=1.1pt] ({5.3+(\a-1)*\cw},1.7) -- ({5.3+\b*\cw-0.04},1.7);
  \draw[\c, line width=1.1pt] ({5.3+(\a-1)*\cw},1.63) -- ({5.3+(\a-1)*\cw},1.77);
  \draw[\c, line width=1.1pt] ({5.3+\b*\cw-0.04},1.63) -- ({5.3+\b*\cw-0.04},1.77);
  \node[tick, text=\c, anchor=north] at ({5.3+(\a+\b-1)*\cw/2-0.02},1.6) {\lab};
}

\draw[vOk, line width=1.1pt] ({5.3+8*\cw},1.0) -- ({5.3+9*\cw-0.04},1.0);
\node[tick, text=vOk, anchor=north east] at ({5.3+9*\cw-0.02},0.93) {9 clean};
\draw[vErr, line width=1.1pt, dashed] ({5.3+9*\cw},1.0) -- ({5.3+10*\cw-0.04},1.0);
\node[tick, text=vErr, anchor=north west] at ({5.3+9*\cw+0.02},0.93) {10 inferred};
\draw[->, vInk!50, line width=0.4pt] ({5.3+9*\cw},1.38) -- ({5.3+9*\cw},1.07);
\node[note, text width=5.9cm] at (5.25,0.55)
  {Inside the bad block, step 9 is tested and found clean, so step 10 is the error without a test: 6 decisions against 15 for halving, with 70 expected step-reads against 132.};

\node[head] at (11.35,3.35) {(c) One vote per view};
\begin{scope}[shift={(11.75,1.45)}, x=0.62cm, y=0.2cm]
\draw[->, vInk!60, line width=0.5pt] (0,0) -- (5.6,0);
\draw[vInk!60, line width=0.5pt] (0,-7.2) -- (0,8.4);
\draw[vErr, dashed, line width=0.6pt] (0,6.13) -- (5.5,6.13);
\draw[vOk, dashed, line width=0.6pt] (0,-6.13) -- (5.5,-6.13);
\node[tick, text=vErr, anchor=west] at (5.55,6.13) {bad};
\node[tick, text=vOk, anchor=west] at (5.55,-6.13) {clean};
\node[tick, anchor=east] at (0,6.13) {$6.1$};
\node[tick, anchor=east] at (0,-6.13) {$-6.1$};
\draw[vPlan, line width=1.0pt] (0,0) -- (1,2.44) -- (2,4.88) -- (3,2.48) -- (4,4.92) -- (5,7.36);
\foreach \x/\y/\v in {1/2.44/+,2/4.88/+,3/2.48/-,4/4.92/+,5/7.36/+} {
  \fill[vPlan] (\x,\y) circle (1.6pt);
  \node[tick, anchor=north] at (\x,-0.2) {$v_\x$};
}
\node[tick, anchor=north] at (2.8,-1.9) {views, one vote each};
\end{scope}
\node[note, text width=4.6cm] at (11.35,-0.25)
  {Auditing a three-step interval: each distinct view adds about $\pm2.4$ to the log-likelihood ratio; repeated votes from one view are correlated and are not counted.};
\end{tikzpicture}}
\caption{\method on the toy trace of Appendix~\ref{app:example}.
\textbf{(a)}~The calibrated miss rate of the verifier grows with the length of
the interval it reads, while its false-alarm rate stays flat, so a decision on
a long interval needs more votes.  \textbf{(b)}~Given step-level priors (shade)
and these rates, the planner never queries the whole 12-step trace: it tests
five blocks first.  Inside the bad block $[9,10]$, it tests step~9, and because
step~9 is clean, step~10 is the error without a test.  The plan takes 6
decisions on this trace against 15 for halving, and 70 expected step-reads
against 132.  \textbf{(c)}~Each decision collects at most one vote per prompt
view, adding about $\pm2.4$ per vote to the log-likelihood ratio until it
crosses $\pm6.1$; repeated votes of one view are not counted, since they are
correlated.}
\label{fig:overview}
\end{figure*}

A long reasoning trace that reaches a wrong answer usually contains a few
faulty steps among many sound ones.  Verifying every step costs time linear in
the trace and repeats the same work on every correct step.  Interval search
does better: a verifier reads a block of steps between two checkpoints and
answers whether the block contains an error, a clean block is certified at
once, and only bad blocks are split until the faulty steps are isolated, as in
adaptive group testing \citep{dorfman1943detection,hwang1972generalized}.  With
a sequential test on each verdict \citep{wald1945sequential}, the faulty steps
are found with a number of decisions that grows with the number of errors
rather than the length of the trace.

This reasoning treats the verifier as a coin of known bias, and a language-model
verifier is not one.  Its reliability depends on what it is asked to read: a
single error in a block of two steps is hard to miss, the same error in a block
of thirty is easy to miss, and a false alarm on a clean block is about as likely
at either length.  Its repeated verdicts on the same prompt are not independent
either, because the same prompt elicits the same reading; five agreeing samples
can carry the evidence of one.  A test calibrated for a symmetric,
length-independent error and fed correlated votes can then certify a block as
clean with far less confidence than its threshold promises.  And halving
ignores both the cost of reading long blocks and where errors are likely, such
as at the step where a model was least confident.

\method makes the verifier's reliability part of the search
(Figure~\ref{fig:overview}).  It calibrates false-alarm and miss rates as
functions of block length for each of several prompt views, with upper
confidence bounds.  It decides each block with a sequential test that takes at
most one vote from each view, which keeps its error guarantee when the views
are independent but votes within a view are not.  It plans where to split with
a dynamic program over step-level priors and the calibrated rates, which may
decline to query a block that is too long to be read reliably and may infer a
sibling's verdict instead of querying it.  The length a verifier should read at
once is therefore an output of the plan, not a constant.

With Qwen2.5-14B-Instruct verifying traces of GSM8K, MATH, Blocksworld, and
HumanEval, the verifier's miss rate rises from 7.4\% on single steps to 55.7\% on
intervals of 32 or more steps, while false alarms stay between 6\% and 8\%.
\method recovers the exact set of faulty steps in 92.0\% of traces, against 89.6\%
for halving with the same test, with 47\% fewer step-reads, and its localizations
raise the share of traces correct after repair from 86.2\% to 89.0\%.  The
assumption behind the guarantee holds only in part: different views of one model
are less correlated than repeated prompts, 0.31 against 0.72, but not
independent, and they reach 8.7\% audit error against a nominal 5\%, half the 16.8\% of
repeated prompts but above the nominal level.

Our contributions are:
\begin{itemize}[leftmargin=*,nosep]
  \item \textbf{Length-aware, asymmetric reliability.}  Miss and false-alarm
  rates are calibrated per prompt view as monotone functions of block length,
  with upper confidence bounds that the test uses directly.
  \item \textbf{One vote per view.}  A sequential test over distinct views
  controls both error types whenever the true rates lie below their bounds,
  however votes within a view are correlated, and we show that repeated votes
  of one view offer no such control.
  \item \textbf{Planned splits.}  A dynamic program over step priors finds the
  plan with the least expected reading cost among binary interval plans,
  including plans that skip queries and infer siblings, in $O(T^3)$ time.
  \item \textbf{Search trees.}  Segments shared by several branches of a search
  tree are certified once, with every branch's guarantee intact, so reading cost
  scales with the number of distinct steps.
\end{itemize}

\section{Preliminaries}
\label{sec:prelim}

\paragraph{Traces and intervals.}
A trace $z_1,\dots,z_T$ has checkpoints $s_0,\dots,s_T$, the state after each
step, and an unknown set $E$ of faulty steps.  For an interval $I=[\ell,r]$,
$\bad(I)=1$ if $I$ contains a faulty step.  The goal is to recover $E$ and then
repair the faulty steps while keeping certified ones.

\paragraph{Views.}
A verifier is queried through $m$ \emph{views}, prompts that present an
interval differently: forward and backward reading of the steps, checking
against the end checkpoint, re-deriving the end checkpoint, or extracting the
equations or actions only (Appendix~\ref{app:views}).  A view $v$ applied to
$I$ returns a verdict $Y_v(I)\in\{0,1\}$, where 1 means ``contains an error.''

\paragraph{Reliability.}
The false-alarm and miss rates of view $v$ on intervals of length $\ell$ are
\begin{align}
\alpha_v(\ell)&=\Pr[Y_v(I)=1\mid\bad(I)=0],\\
\beta_v(\ell)&=\Pr[Y_v(I)=0\mid\bad(I)=1].
\end{align}

\begin{assumption}[Independent views]
\label{ass:views}
Given the trace, the verdicts of distinct views on one interval are
independent.  Verdicts of one view may be arbitrarily dependent.
\end{assumption}

\noindent
The assumption is weaker than independence of repeated samples, which fails
for a language model queried twice with the same prompt, and it is what a panel
of diverse judges approximates \citep{verga2024juries}.

\paragraph{Cost.}
Reading an interval of length $\ell$ once costs $\ell+\kappa$ step-reads, where
$\kappa$ accounts for its two checkpoints.  A plan's cost is the total number
of step-reads over all votes, which tracks verifier input tokens.

\section{\method}
\label{sec:method}

\subsection{Calibrated Reliability}
\label{sec:calib}

On a development set of intervals with known labels, constructed by inserting
verified errors into verified clean traces and by annotating real failures,
\method estimates $\alpha_v(\ell)$ and $\beta_v(\ell)$ by length bin, fits each as
a monotone function of length by isotonic regression, nondecreasing for misses,
and replaces each estimate by a one-sided Clopper--Pearson upper bound $\ab_v(\ell)$
and $\bb_v(\ell)$ at a calibration risk $\delta_{\mathrm{cal}}$ split across views and
bins.  A view is usable at length $\ell$ only if $\ab_v(\ell)+\bb_v(\ell)<1$; beyond
that length it carries no evidence, which is where long intervals fail
(Figure~\ref{fig:overview}a).

\subsection{Auditing with One Vote per View}
\label{sec:audit}

To decide an interval $I$ of length $\ell$, \method queries usable views one at a
time, each at most once, and accumulates
\begin{gather}
\Lambda_n=\sum_{i=1}^n\lambda_{v_i}(Y_{v_i}),\notag\\
\lambda_v(1)=\log\frac{1-\bb_v}{\ab_v},\quad
\lambda_v(0)=\log\frac{\bb_v}{1-\ab_v},
\label{eq:llr}
\end{gather}
with rates evaluated at $\ell$.  It decides ``bad'' when $\Lambda_n\ge a$ and ``clean''
when $\Lambda_n\le-b$.  If the views run out first, the interval is
\emph{unresolved}: it is split as if bad, so that no unresolved interval is
certified, and an unresolved single step is reported as a suspect rather than
an error.  Views are ordered by the evidence they are expected to add per
step-read, so cheap and sharp views are asked first, and the order may depend on
earlier verdicts.

\subsection{Planning the Splits}
\label{sec:plan}

\method assigns each step a prior probability $p_t$ of being faulty, calibrated on
development traces from the generator's confidence and the step's type, and
treats steps as independent.  The probability that $I$ is bad is
$q(I)=1-\prod_{t\in I}(1-p_t)$.  Testing $I$ with conditional probability $q$ of being
bad costs, in expectation,
\begin{equation}
c(I,q)=(|I|+\kappa)\bigl[q\,N_1(|I|)+(1-q)\,N_0(|I|)\bigr],
\label{eq:cost}
\end{equation}
where $N_1$ and $N_0$ are Wald's approximations to the expected number of votes
when the interval is bad or clean, $a$ and $b$ divided by the average
Kullback--Leibler divergence per vote at that length, capped at the number of
usable views.

A plan resolves an interval in one of two states, unknown or known to be bad.
Let $U(I)$ and $K(I)$ be the least expected cost in each.  Then
\begin{align}
U(I)&=\min\Bigl\{c(I,q(I))+q(I)\,K(I),\notag\\
&\qquad\quad\ \min_{m}\,[U(L_m)+U(R_m)]\Bigr\},
\label{eq:U}\\
K(I)&=\min_{m,\,(A,B)}\Bigl\{c(A,\tilde q)+\tilde q\,[K(A)+U(B)]\notag\\
&\qquad\qquad\ +(1-\tilde q)\,K(B)\Bigr\},
\label{eq:K}
\end{align}
with $K$ of a single step equal to 0, where $L_m$ and $R_m$ split $I$ after step
$m$, $(A,B)$ is either $(L_m,R_m)$ or $(R_m,L_m)$, and $\tilde q=q(A)/q(I)$ is the
probability that $A$ is bad given that $I$ is.  The first option of $U$ tests $I$
and resolves it further only if it is bad; the second splits it without a test,
which the plan prefers for long intervals that would need many votes or are
likely to be bad anyway.  In $K$, a bad interval tests one part: if that part is
bad, the other part keeps its prior; if it is clean, the other part must be bad
and is not tested.  The program runs over all $O(T^2)$ intervals and $O(T)$
split points, in $O(T^3)$ time, and its argmins define the plan.

\begin{algorithm}[t]
\caption{\method}
\label{alg:sieve}
\small
\begin{algorithmic}[1]
\State compute $p_t$, $\ab_v(\ell)$, $\bb_v(\ell)$; solve Eqs.~\ref{eq:U}--\ref{eq:K}
\State $\mathcal Q\gets\{([1,T],\textsc{unknown})\}$; $\widehat E\gets\emptyset$
\While{$\mathcal Q\neq\emptyset$}
  \State pop $(I,\sigma)$; follow the plan's action for $(I,\sigma)$
  \If{the action splits without a test}
    \State push both parts as \textsc{unknown}
  \Else
    \State audit the tested part $A$ with one vote per view
    \If{$A$ is clean and $\sigma=\textsc{bad}$} push $(B,\textsc{bad})$
    \ElsIf{$A$ is bad or unresolved}
      \State push $(A,\textsc{bad})$, and $(B,\textsc{unknown})$ if $\sigma=\textsc{bad}$
    \EndIf
  \EndIf
  \State add every single step in state \textsc{bad} to $\widehat E$
\EndWhile
\State repair each step of $\widehat E$ in a window between trusted checkpoints
\end{algorithmic}
\end{algorithm}

\subsection{Repair}
\label{sec:repair}

Each localized step is regenerated in a small window between the nearest
certified checkpoints, adjacent windows are merged and repaired from left to
right, and every rewritten window is audited again with the same test.  The
plan for a rewritten window is recomputed with the window's new length.

\subsection{Search Trees}
\label{sec:tree}

Tree search and beam decoding produce many traces that share prefixes.  \method
splits the tree into \emph{segments}, maximal paths between branch points and
leaves, and plans and audits each segment once, starting from the checkpoint at
its root.  A segment certified clean is clean for every branch through it, and a
branch is certified when all of its segments are.  Errors found in a shared
segment are repaired once, and the branches below it are re-audited only where
the repair changed a checkpoint they read.

\begin{table*}[t]
\centering
\small
\setlength{\tabcolsep}{6pt}
\begin{tabular}{@{}lccccc@{}}
\toprule
Method & Exact recovery & Missed errors & False localizations & Verifier calls & Step-reads \\
\midrule
Step-by-step audit & 87.6 & 4.2\% & 9.1\% & 99.2 & 306 \\
Halving, one verdict & 81.7 & 12.8\% & 7.1\% & \textbf{11.4} & \textbf{145} \\
Halving, repeated votes of one view & 84.6 & 10.2\% & 6.3\% & 46.7 & 514 \\
Halving, one vote per view & 89.6 & 5.0\% & 4.1\% & 40.2 & 426 \\
\method, uniform priors & 91.8 & 3.6\% & 2.7\% & 29.8 & 273 \\
\method & \textbf{92.0} & \textbf{3.4\%} & \textbf{2.6\%} & 26.1 & 224 \\
\midrule
Oracle step priors & 92.5 & 3.0\% & 2.4\% & 23.7 & 201 \\
\bottomrule
\end{tabular}
\caption{Error localization with Qwen2.5-14B-Instruct as verifier, over all four
tasks: share of traces whose localized set equals the true set (\%), share of
faulty steps missed, share of localized steps that are not faulty, and verifier
calls and step-reads per trace.  Bold marks the best non-oracle value.}
\label{tab:main}
\end{table*}

\section{Analysis}
\label{sec:analysis}

\paragraph{Validity of one vote per view.}
The test's guarantee survives conservative rates and correlated samples.

\begin{proposition}[Audit]
\label{prop:audit}
Under Assumption~\ref{ass:views}, if $\alpha_v(\ell)\le\ab_v(\ell)$,
$\beta_v(\ell)\le\bb_v(\ell)$, and $\ab_v+\bb_v<1$ for every view used, then for any
order of views, possibly chosen adaptively,
\begin{gather*}
\Pr[\text{decide bad}\mid\bad(I)=0]\le e^{-a},\\
\Pr[\text{decide clean}\mid\bad(I)=1]\le e^{-b}.
\end{gather*}
\end{proposition}

\noindent\textit{Proof.}
Under a clean interval, a vote of view $v$ is 1 with probability
$\alpha_v\le\ab_v$, so
$\mathbb E[e^{\lambda_v(Y)}]=\alpha_v\frac{1-\bb_v}{\ab_v}+(1-\alpha_v)\frac{\bb_v}{1-\ab_v}$.
This is increasing in $\alpha_v$ when $\ab_v+\bb_v<1$ and equals 1 at
$\alpha_v=\ab_v$, so it is at most 1.  By Assumption~\ref{ass:views}, the next
view's vote is independent of earlier ones given the label, so $e^{\Lambda_n}$ is
a nonnegative supermartingale starting at 1, also when the next view is chosen
from earlier verdicts.  Ville's inequality \citep{ville1939etude} gives
$\Pr[\sup_ne^{\Lambda_n}\ge e^a]\le e^{-a}$.  Under a bad interval, the same
argument applied to $e^{-\Lambda_n}$, with $\beta_v\le\bb_v$, gives the second
bound.\hfill$\square$

\noindent
Section~\ref{sec:votes} measures how far real views are from this assumption.
Repeated votes of one view void this argument.  If a view answers the same way
every time it sees a prompt, $n$ of its votes move $\Lambda$ by $n$ times the
same increment, and the probability of a wrong decision is that view's error
rate however large $n$ is, not $e^{-a}$.  Bounding the error of such a test
would require a model of the within-view dependence, which \method avoids.

\paragraph{Exact recovery.}
Allocating the risk over the plan's tests yields a family-wise guarantee.

\begin{theorem}[Recovery]
\label{thm:recovery}
Let $S$ be the set of intervals that the plan audits on some branch, and let
every audit use $a=b=\log(M/\delta)$ with $M\ge|S|$; let the calibration
bounds hold for all views and lengths, which happens with probability at least
$1-\delta_{\mathrm{cal}}$.  Then with probability at least
$1-\delta-\delta_{\mathrm{cal}}$, every step in $\widehat E$ is faulty, and every
faulty step is in $\widehat E$ or in an interval reported as unresolved.
\end{theorem}

\noindent\textit{Proof sketch.}
The plan is fixed before any audit, so $S$ is a fixed set of intervals that
contains every interval a run can audit, whichever adaptive path it takes.  By
Proposition~\ref{prop:audit} and a union bound over $S$, all audits are correct
with probability at least $1-\delta$ on the calibration event.  On that event,
every inference of a sibling is correct, since it follows from a correct bad
parent and a correct clean sibling, and every certified interval is clean, so no
faulty step is discarded and no clean step is reported.  Appendix~\ref{app:proofs}
gives the details.\hfill$\square$

\paragraph{Optimal plans.}
The dynamic program is exact for the model it optimizes.

\begin{proposition}[Planning]
\label{prop:plan}
With independent step priors and the cost of Equation~\ref{eq:cost}, the plan
defined by Equations~\ref{eq:U} and~\ref{eq:K} has the least expected cost among
all binary interval plans, which test contiguous intervals, split them in two,
may skip tests, and infer siblings.  It is computed in $O(T^3)$ time.
\end{proposition}

\noindent\textit{Proof sketch.}
A binary interval plan is a decision tree whose states are intervals with one
of two pieces of knowledge, unknown or bad, because with independent steps the
outcome of testing one part changes the other part's distribution only
through the parent's badness: if the tested part is bad, the other part is
again at its prior; if it is clean, the other part is bad.  The expected cost is
additive over the subtrees, so the Bellman equations~\ref{eq:U}--\ref{eq:K}
characterize the optimum.  There are $O(T^2)$ intervals and $O(T)$ choices each.
\hfill$\square$

\noindent
The set $S$ is computed from the plan by following both outcomes of every test.
It never exceeds the $T(T+1)/2$ intervals of the trace, and it has at most $2T-1$
members when every interval is always split at the same point, as in halving.
Halving with tests of both children is one binary interval plan, so the planned
cost is never higher in expectation under the model.  The model affects only
cost: Theorem~\ref{thm:recovery} holds for any plan, so wrong priors or wrong
vote estimates make the search slower but not less reliable.  For a single error,
a uniform prior, and constant reliability, the problem reduces to searching with
unequal test costs \citep{garey1972optimal}.

\paragraph{Shared segments.}
Certifying a segment once is enough for every branch.

\begin{proposition}[Search trees]
\label{prop:tree}
An audit of a segment depends only on the segment's steps and its start and end
checkpoints, which are the same for every branch through it.  Hence the
guarantees of Theorem~\ref{thm:recovery} hold for every branch when each
segment of a tree with $N$ distinct steps is planned and audited once, with $T$
replaced by $N$ in the risk allocation, and the reading cost is the sum over
segments rather than over branches.
\end{proposition}

\noindent\textit{Proof.}
The verifier's input for an interval is the problem, the interval's steps, and
its two checkpoints, so every branch through a segment would pose identical
queries, and one set of verdicts serves all of them.  The audited intervals of all
segments are nodes of binary trees over $N$ distinct steps in total, so there are
at most $2N-1$ of them, and the union bound of Theorem~\ref{thm:recovery} applies
with $N$.\hfill$\square$

\section{Experiments}
\label{sec:experiments}

\subsection{Setup}
\label{sec:setup}

\paragraph{Traces.}
Qwen2.5-7B-Instruct \citep{yang2024qwen25} generates the traces, and
Qwen2.5-14B-Instruct is the verifier.  We audit 500 traces each from GSM8K
\citep{cobbe2021gsm8k}, ProcessBench's MATH split \citep{zheng2025processbench},
and PlanBench Blocksworld \citep{valmeekam2023planbench}, each balanced between
250 clean and 250 faulty traces, and 164 program traces for HumanEval
\citep{chen2021codex}, one per problem, split into 82 clean and 82 faulty.  An average trace has 32 steps; about 60\% of faulty traces
contain one error, 30\% two, and 10\% three.  Faulty steps are labeled by task
(Appendix~\ref{app:labels}): exact arithmetic checks with manual annotation of
semantic errors for GSM8K, ProcessBench's first critical error for MATH,
simulator checks of preconditions and transitions for Blocksworld, and the
mutated statement of a verified program for HumanEval.  The faulty traces of
GSM8K and Blocksworld are split evenly between natural failures and controlled
mutations, and HumanEval uses mutations only.

\paragraph{Configuration.}
The five views are forward reading, backward reading, checkpoints only,
symbolic content only, and re-derivation of the end checkpoint
(Appendix~\ref{app:views}).  Rates are calibrated in the length bins 1, 2--3,
4--7, 8--15, 16--31, and 32--63 with $\delta_{\mathrm{cal}}=0.01$, the family-wise
risk is $\delta=0.05$, and each trace may use at most 64 verifier calls.

\paragraph{Baselines and metrics.}
\emph{Step-by-step audit} tests every step with the same one-vote-per-view
test.  The halving baselines split every interval in half and test both
children, deciding each interval by one verdict, by repeated votes of a single
view under the same sequential test, or by one vote per view.  \method with
uniform priors and with oracle step priors brackets the effect of the priors.
\emph{Exact recovery} is the share of traces whose localized set equals the true
set of faulty steps, \emph{missed errors} the share of faulty steps not
localized, and \emph{false localizations} the share of localized steps that are
not faulty.  The \emph{audit error} is the share of traces in which at least one
audit decision is wrong, whose nominal level is $\delta=5\%$.

\begin{figure}[t]
\centering
\includegraphics[width=\columnwidth]{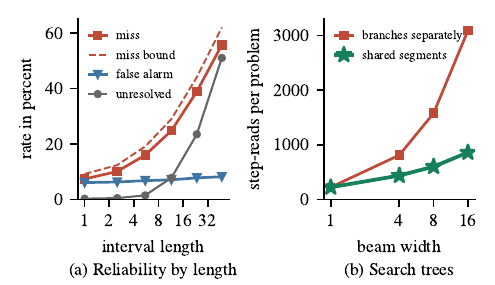}
\caption{(a)~Calibrated miss rate, its upper confidence bound, false-alarm
rate, and share of unresolved audits by interval length.  (b)~Step-reads per
problem when the branches of a beam are audited separately or with shared
segments.  Appendix~\ref{app:numbers} lists the numbers.}
\label{fig:rel}
\end{figure}

\subsection{Main Results}
\label{sec:main}

\begin{table}[t]
\centering
\small
\setlength{\tabcolsep}{3pt}
\begin{tabular}{@{}lccccc@{}}
\toprule
Method & GSM8K & MATH & BW & HE & Macro \\
\midrule
Step-by-step & 91.2 & 82.5 & 90.1 & 86.4 & 87.6 \\
Halving, one vote & 86.7 & 75.4 & 84.0 & 80.7 & 81.7 \\
Halving, per view & 92.8 & 85.4 & 92.1 & 88.2 & 89.6 \\
\method & \textbf{94.3} & \textbf{88.4} & \textbf{94.0} & \textbf{91.2} & \textbf{92.0} \\
\bottomrule
\end{tabular}
\caption{Exact recovery (\%) by task; BW is Blocksworld and HE HumanEval.}
\label{tab:tasks}
\end{table}

\method recovers the exact set of faulty steps in 92.0\% of traces, against 89.6\%
for halving with one vote per view and 87.6\% for a step-by-step audit
(Table~\ref{tab:main}).  It misses 3.4\% of errors and localizes a clean step
2.6\% of the time, and it reads 224 steps per trace, 47\% fewer than halving with
the same test and 27\% fewer than a step-by-step audit.  Halving with a single
verdict is the cheapest method, at 145 step-reads, but it misses 12.8\% of errors
and recovers only 81.7\% of traces exactly.  Repeating one view's votes is the
worst use of verification: it reads 514 steps, the most of any method, and
recovers 84.6\%, less than one vote per view at 426 step-reads.  Oracle step priors
would save another 23 step-reads and add 0.5 points.

The ordering holds on every task (Table~\ref{tab:tasks}).  MATH is the hardest, at
88.4\% for \method, consistent with its long natural-language steps being the
hardest to audit, and Blocksworld and GSM8K the easiest, at 94.0\% and 94.3\%,
where state changes are explicit.

\subsection{Reliability and Interval Length}
\label{sec:length}

The verifier's misses grow steeply with length while its false alarms barely
change (Figure~\ref{fig:rel}a).  The miss rate rises from 7.4\% on single steps to
24.8\% on 8--15 steps and 55.7\% on 32--63 steps, and its upper bound from 9.2\% to
62.0\%, while false alarms rise only from 6.1\% to 8.2\%.  Decisions on longer
intervals need more votes, 3.1 on single steps and 5.0, all available views, on
the longest, and more of them end unresolved: 7.8\% at 8--15 steps, 23.5\% at
16--31, and 51.0\% at 32--63.  The planner therefore rarely audits an interval of
32 or more steps and splits it without a query instead.

\subsection{Correlated Votes}
\label{sec:votes}

\begin{table}[t]
\centering
\small
\setlength{\tabcolsep}{3pt}
\begin{tabular}{@{}lccc@{}}
\toprule
Votes from & Correlation & Nominal & Audit error \\
\midrule
One prompt, repeated & 0.72 & 5\% & 16.8\% \\
Five views, one model & \textbf{0.31} & 5\% & \textbf{8.7\%} \\
\bottomrule
\end{tabular}
\caption{Mean pairwise correlation of verdicts on the same interval and the
share of traces with a wrong audit decision, against the nominal $\delta=5\%$.}
\label{tab:corr}
\end{table}

Table~\ref{tab:corr} tests the assumption on which the guarantee rests, and
the answer is mixed.  Repeated votes of one prompt are highly correlated, with a
mean pairwise correlation of 0.72, and the resulting audits err on 16.8\% of
traces against a nominal 5\%.  Different views of the same model are much less
correlated, 0.31, and cut the audit error to 8.7\%, but they are not
conditionally independent, so the single-model configuration does not attain
the 5\% guarantee.  The results of Table~\ref{tab:main} should therefore be read
as substantially more reliable than repeated prompting rather than as meeting
the nominal level.  The configuration that Assumption~\ref{ass:views} describes
more closely is a panel in which each view is answered by a different model,
calibrated per model--view pair, for example Qwen2.5-14B-Instruct,
Llama-3.1-8B-Instruct, Gemma-2-9B-it, Mistral-Nemo-Instruct-2407, and Phi-4;
we have not measured its audit error and do not claim that it attains the
nominal level.

\subsection{Planned versus Halving Splits}
\label{sec:planned}

\begin{table}[t]
\centering
\small
\setlength{\tabcolsep}{3pt}
\begin{tabular}{@{}lccc@{}}
\toprule
Planner & Exact & Step-reads & Relative \\
\midrule
Halving & 89.6 & 426 & 1.00$\times$ \\
Length-aware balanced split & 90.8 & 318 & 0.75$\times$ \\
\method, uniform priors & 91.8 & 273 & 0.64$\times$ \\
\method, calibrated priors & \textbf{92.0} & \textbf{224} & \textbf{0.53$\times$} \\
\midrule
Oracle priors & 92.5 & 201 & 0.47$\times$ \\
\bottomrule
\end{tabular}
\caption{Split planners with the same audit: exact recovery (\%), step-reads per
trace, and cost relative to halving.}
\label{tab:plan}
\end{table}

Planning mostly saves cost (Table~\ref{tab:plan}).  Splitting into balanced parts
whose length respects the calibrated reliability already reads 25\% fewer steps
than halving, the dynamic program with uniform priors 36\% fewer, and with
calibrated priors 47\% fewer; oracle priors would reach 53\%.  Exact recovery
changes much less, from 89.6\% to 92.0\%, and removing the priors costs 0.2 points
but 49 step-reads, consistent with Theorem~\ref{thm:recovery}, which depends on the
audits' calibration and not on the accuracy of the priors.

\subsection{Repair}
\label{sec:repair-results}

\begin{table}[t]
\centering
\small
\setlength{\tabcolsep}{3pt}
\begin{tabular}{@{}lccc@{}}
\toprule
Localization & Repaired & Correct & Regenerated \\
\midrule
Step-by-step & 82.0\% & 84.1\% & 5.8 \\
Halving, one verdict & 74.8\% & 78.3\% & 8.4 \\
Halving, one per view & 84.0\% & 86.2\% & 5.1 \\
\method & \textbf{87.3\%} & \textbf{89.0\%} & \textbf{4.3} \\
\midrule
Oracle locations & 90.1\% & 91.8\% & 3.8 \\
\bottomrule
\end{tabular}
\caption{Repair after localization: share of faulty traces repaired, share of
traces correct after repair, and steps regenerated per trace.}
\label{tab:repair}
\end{table}

Better localization carries over to repair (Table~\ref{tab:repair}).  With the same
repair procedure, \method's localizations lead to successful repairs in 87.3\%
of faulty traces and to 89.0\% correct traces overall, against 84.0\% and 86.2\%
for halving with one vote per view, while regenerating fewer steps, 4.3 against
5.1.  Fewer false localizations mean fewer clean steps rewritten, and narrower
localized windows mean less regeneration; oracle error locations leave 2.8 points
of headroom.

\subsection{Search Trees}
\label{sec:tree-results}

Sharing certified segments makes auditing a beam far cheaper than auditing its
branches separately (Figure~\ref{fig:rel}b).  With a beam of 4, shared segments
read 438 steps against 812, 46.1\% fewer; with 8, 61.9\% fewer; and with 16, 861
against 3,091, 72.1\% fewer.  The saving grows with the beam but more slowly than
the number of branches, because it depends on how much of each branch is a
prefix shared with others.

\subsection{Ablations}
\label{sec:ablation}

\begin{table}[t]
\centering
\small
\setlength{\tabcolsep}{3pt}
\begin{tabular}{@{}lccc@{}}
\toprule
Configuration & Exact & Reads & Audit err. \\
\midrule
\method & \textbf{92.0} & 224 & \textbf{8.7\%} \\
$-$ length calibration & 86.7 & \textbf{190} & 14.5\% \\
One view, repeated & 86.0 & 337 & 15.9\% \\
Uniform step priors & 91.8 & 273 & 8.8\% \\
Halving splits & 89.6 & 426 & 8.9\% \\
$-$ sibling inference & 92.0 & 281 & 8.7\% \\
$-$ query-free splits & 92.0 & 260 & 8.7\% \\
$-$ confidence bounds & 89.0 & 205 & 12.1\% \\
\bottomrule
\end{tabular}
\caption{Ablations: exact recovery (\%), step-reads per trace, and audit error.  One view, repeated: \method's plan with repeated votes of a single view.}
\label{tab:ablation}
\end{table}

The ablations separate reliability from cost (Table~\ref{tab:ablation}).
Reliability comes from the audit: without length calibration, the test treats
long intervals as if they were as reliable as short ones, audit error rises to
14.5\%, and exact recovery falls by 5.3 points, although fewer steps are read;
using point estimates instead of upper confidence bounds raises audit error to
12.1\%, and repeated votes of one view to 15.9\%.  With \method's plan, repeated votes
read 337 steps against 514 under halving and recover 86.0\% of traces against
84.6\%, so planning lowers the cost but cannot remove the blind spot that
correlated votes share.  Cost comes from the plan:
uniform priors, halving splits, no sibling inference, and no splits without a
query leave exact recovery within 2.4 points and audit error within 0.2 points,
but raise step-reads from 224 to between 260 and 426.  Inferring siblings alone
saves 57 step-reads per trace.

\section{Related Work}
\label{sec:related}

\paragraph{Process verification and error localization.}
Outcome verifiers rank complete solutions \citep{cobbe2021training}, and
process supervision scores every step \citep{uesato2022solving,lightman2023verify},
with step labels obtained from Monte Carlo rollouts in Math-Shepherd and
OmegaPRM \citep{wang2024mathshepherd,luo2024omegaprm}.  OmegaPRM and ELPO locate a
first critical error by binary search or as a training signal
\citep{luo2024omegaprm,liang2026elpo}, and TTEL chooses a truncation point from
feedback-conditioned token probabilities \citep{chitale2026ttel}.  SWAP verifies
steps against an entailment-graph world model \citep{xiong2025deliberate}, and
MLR separates plan descriptors from step execution \citep{xiong2026enhancing}.
These methods spend checks per step or per first error; \method spends them per
interval, plans their sizes, and accounts for how reliability changes with
size.

\paragraph{Group testing and sequential tests.}
Group testing finds defective items by testing pools
\citep{dorfman1943detection}, with adaptive splitting
\citep{hwang1972generalized} and a large literature on noisy tests
\citep{aldridge2019group}.  Sequential probability-ratio tests decide with the
fewest expected samples \citep{wald1945sequential}, and anytime-valid inference
rests on nonnegative supermartingales and Ville's inequality
\citep{ville1939etude,ramdas2022game}.  \method's audits are such tests, with
heterogeneous, conservatively bounded rates and evidence restricted to
independent views, and its planner extends optimal identification with unequal
test costs \citep{garey1972optimal} to pools whose reliability depends on their
size.

\paragraph{Judges and test-time compute.}
Self-consistency and Tree of Thoughts spend compute on sampling and search
\citep{wang2023selfconsistency,yao2023tree}, and compute-optimal scaling studies
how to allocate it \citep{snell2024scaling}.  Panels of diverse judges are more
reliable than repeated calls to one \citep{verga2024juries}, which is the
behavior that \method's one-vote-per-view test turns into a guarantee.

\section{Conclusion}
\label{sec:conclusion}

How much a verifier should read at once depends on how quickly its misses grow
with length, on where errors are likely, and on how much each reading costs.
\method calibrates the first, plans with the second and third, and decides each
interval from independent views rather than repeated votes, so that its
guarantees hold for the verifier it has rather than the one a symmetric model
assumes.  The same certificates are shared across the branches of a search tree.  On
four tasks, \method recovers the exact faulty steps of 92.0\% of traces with 47\%
fewer step-reads than halving, length calibration and view diversity decide its
reliability, and priors and planning decide its cost.  Views of a single model
remain correlated, and whether a panel of different models attains the nominal
error level is still to be measured.

\section*{Limitations}

\method's guarantee assumes conditionally independent views, and our
measurements show that views of one model are not: their verdicts correlate at
0.31, and the audit error of the default configuration is 8.7\% against a nominal
5\%.  A panel of different models is the natural remedy, at the cost of serving
several verifiers, but we have not measured its audit error.  Calibration must also transfer from development intervals to
test traces, and intervals of 32 or more steps are unresolved half of the time, so
very long blocks cannot be certified in one piece.  The planner assumes
independent step errors, which affects cost but not the guarantee.

\bibliography{references}

\newpage
\appendix

\section{Worked Example}
\label{app:example}

This appendix recomputes Figure~\ref{fig:overview}.  The trace has $T=12$ steps,
and the step priors are $p_5=0.30$, $p_{10}=0.20$, $p_{11}=0.10$, and $0.02$ for every
other step.  A single family of views has false-alarm rate $\alpha=0.08$ at every
length and miss rate $\beta(\ell)=0.04+0.022(\ell-1)$, from 0.04 at one step to 0.28 at
twelve.  The plan below can audit 19 distinct intervals on some branch, so $M=2T-1=23$
is a valid bound, and with $\delta=0.05$ the thresholds are
$a=b=\log(23/0.05)=6.13$; the checkpoint overhead is $\kappa=2$.

\paragraph{Votes per decision.}
Wald's approximations give $N_1=2.7$ and $N_0=2.3$ votes for a single step and
$N_1=4.9$ and $N_0=6.7$ for the whole trace: a long clean interval is slow to
certify because each clean verdict carries little evidence when misses are
frequent.

\paragraph{The plan.}
Solving Equations~\ref{eq:U} and~\ref{eq:K} gives an expected cost of 70.2
step-reads.  The plan does not test $[1,12]$; it splits it into $[1,4]$, $[5]$,
$[6,8]$, $[9,10]$, and $[11,12]$ without tests and tests each of these.  Inside a bad
block, it tests one part first: $[1]$ in $[1,4]$, $[6]$ in $[6,8]$, $[9]$ in
$[9,10]$, and $[12]$ in $[11,12]$.  Halving with tests of both children has an expected
cost of 131.7 step-reads.

\paragraph{The run.}
With errors at steps 5 and 10, the plan tests $[1,4]$, $[5]$, $[6,8]$, $[9,10]$, $[9]$,
and $[11,12]$, six decisions: $[5]$ is bad and is an error, $[9,10]$ is bad and $[9]$
clean, so step 10 is the error without a test.  Halving tests $[1,12]$, its two
halves, four quarters, $[4,5]$, $[6]$, $[10,11]$, $[12]$, and the four single steps
4, 5, 10, and 11, fifteen decisions.

\paragraph{One audit.}
For a three-step interval, $\beta(3)=0.084$, so a vote ``bad'' adds
$\log(0.916/0.08)=2.44$ and a vote ``clean'' adds $\log(0.084/0.92)=-2.39$.  With
votes $+,+,-,+,+$ from five views, $\Lambda$ is $2.44$, $4.88$, $2.48$, $4.92$, and $7.36$,
and the interval is declared bad at the fifth view.

\section{Calibration and Views}
\label{app:views}

\paragraph{Views.}
The views present an interval as: the steps in order with both checkpoints;
the steps in reverse order, asking whether each follows from what precedes it;
the start checkpoint and the end checkpoint only, asking whether the end can be
re-derived from the start in the stated number of steps; the equations,
program statements, or actions alone, without prose; and a re-derivation of the
end checkpoint by the verifier, compared with the claimed one.  Each view is a
different prompt; its verdict is read from the first label.

\paragraph{Calibration intervals.}
Clean intervals come from traces whose steps were verified, by execution where
possible.  Bad intervals come from inserting one verified error, such as an
arithmetic slip, a wrong operand, or an invalid action, into a clean interval
at a random position, and from annotated failures.  Rates are estimated in
length bins of geometrically increasing width, fitted by isotonic regression,
and bounded by one-sided Clopper--Pearson intervals with $\delta_{\mathrm{cal}}$
divided over views and bins.

\paragraph{Step priors.}
The prior $p_t$ is a logistic function of the step's mean token log-probability
under the generator, its type, and its position, fitted on development traces
with annotated faulty steps and recalibrated by isotonic regression.

\section{Proofs}
\label{app:proofs}

\paragraph{Theorem~\ref{thm:recovery}.}
Let $\mathcal C$ be the event that every calibration bound holds, with
$\Pr[\mathcal C]\ge1-\delta_{\mathrm{cal}}$.  For each interval $I\in S$, consider
the event that $I$ is audited and its audit errs.  On $\mathcal C$, the audit of $I$
errs with probability at most $e^{-a}=\delta/M$ by Proposition~\ref{prop:audit},
whatever the history that led to it, so a union bound over the fixed set $S$
bounds the probability that any audit errs by $|S|\delta/M\le\delta$.  Suppose no audit errs.  An interval
certified clean contains no faulty step, so no faulty step is lost by
certification.  An interval in state \textsc{bad} is bad: either it was audited
bad, or it is the sibling of a part audited clean within a parent in state
\textsc{bad}, which by induction is bad.  Hence every single step placed in
$\widehat E$ is faulty.  Every faulty step lies in an interval that is never
certified, so it reaches a single step in state \textsc{bad} or remains inside an
unresolved interval.

\section{Faulty-Step Labels}
\label{app:labels}

\paragraph{GSM8K.}
Equations are checked with exact arithmetic, and annotators add semantic errors
that arithmetic does not catch, such as using the wrong quantity.  Half of the
faulty traces are natural failures of the generator, and half are controlled
mutations of correct traces.

\paragraph{MATH.}
We use ProcessBench's annotated first critical error.  Later steps that depend
on it are not labeled faulty, so a method that localizes such a step is counted as
making a false localization.

\paragraph{Blocksworld.}
Invalid actions are identified by the simulator's precondition and
state-transition checks, in natural invalid plans and in plans obtained by
mutating valid ones.

\paragraph{HumanEval.}
Verified correct programs receive local mutations of their syntax trees: a wrong
operator, variable, branch condition, or call.  The mutated statement is the
faulty step.  Each of the 164 problems contributes one trace, 82 clean and 82 with a
localizable mutation.  Natural failures are not used, because their faulty
steps are not labeled precisely without manual localization.

\section{Numbers behind Figure~\ref{fig:rel}}
\label{app:numbers}

\begin{center}
\small
\setlength{\tabcolsep}{3pt}
\begin{tabular}{@{}lccccc@{}}
\toprule
Length & False al. & Miss & Bound & Votes & Unres. \\
\midrule
1 & 6.1\% & 7.4\% & 9.2\% & 3.1 & 0.3\% \\
2--3 & 6.3\% & 10.1\% & 12.4\% & 3.2 & 0.5\% \\
4--7 & 6.8\% & 16.0\% & 19.1\% & 3.5 & 1.5\% \\
8--15 & 7.1\% & 24.8\% & 29.0\% & 4.1 & 7.8\% \\
16--31 & 7.8\% & 38.9\% & 44.1\% & 4.8 & 23.5\% \\
32--63 & 8.2\% & 55.7\% & 62.0\% & 5.0 & 51.0\% \\
\bottomrule
\end{tabular}
\end{center}

\noindent
Rates are calibrated per bin (false al.: false alarm), the bound is the
one-sided Clopper--Pearson bound on the miss rate used by the test, votes are the mean number of views asked per decision,
and unresolved (unres.) audits exhaust the five views without crossing a
threshold.

\begin{center}
\small
\begin{tabular}{@{}lccc@{}}
\toprule
Beam & Separately & Shared & Reduction \\
\midrule
1 & 224 & 224 & 0\% \\
4 & 812 & 438 & 46.1\% \\
8 & 1{,}580 & 602 & 61.9\% \\
16 & 3{,}091 & 861 & 72.1\% \\
\bottomrule
\end{tabular}
\end{center}

\noindent
Step-reads per problem when the branches of a beam are audited one by one or
with certified segments shared.

\end{document}